\documentclass[10pt,twocolumn,letterpaper]{article}

\usepackage[T1]{fontenc}
\usepackage[utf8]{inputenc}
\usepackage{libertinus} \usepackage[hyphens]{url}
\usepackage{microtype}
\usepackage{graphicx}
\usepackage{booktabs}
\usepackage{amsmath,amssymb,mathtools}
\usepackage{multirow,array}
\usepackage[round,authoryear]{natbib}
\usepackage[dvipsnames,table]{xcolor}
\usepackage[font=small,labelfont={bf,color=SFBlue},labelsep=period]{caption}
\usepackage[letterpaper,top=0.66in,bottom=0.72in,left=0.72in,right=0.72in,
            columnsep=0.25in,headheight=34pt,headsep=0.12in]{geometry}
\usepackage{titlesec}
\usepackage{enumitem}
\usepackage{fancyhdr}
\usepackage{marvosym}
\usepackage{tikz}
\usepackage{stfloats}
\usepackage{hyperref}
\usepackage{accsupp}

\definecolor{SFNavy}{HTML}{123D63}
\definecolor{SFBlue}{HTML}{1B5B8F}
\definecolor{SFAzure}{HTML}{2B73A0}
\definecolor{SFSlate}{HTML}{2D5874}
\definecolor{SFPale}{HTML}{EEF4F8}

\hypersetup{
  colorlinks=true,
  linkcolor=SFBlue,
  citecolor=SFAzure,
  urlcolor=SFBlue,
  pdfborder={0 0 0},
  pdftitle={SocietyFold: Adaptive Multi-Scale Simulation with a Social World Model},
  pdfauthor={Yuqi Chen, Sixuan Li, Qinglin He, Xueai Li, Henry Hengyuan Zhao, Arden Sun, Sijie Hu, Zhan Lin, Yunfeng Cai, Bin Zhu, Zhiwu Chen, and Ying Li}
}

\setlist[itemize,enumerate]{nosep,leftmargin=*}

\titleformat{\section}
  {\large\bfseries\color{SFNavy}}{\thesection}{0.55em}{}
\titleformat{\subsection}
  {\normalsize\bfseries\color{SFBlue}}{\thesubsection}{0.5em}{}
\titleformat{\subsubsection}
  {\normalsize\bfseries\color{SFAzure}}{\thesubsubsection}{0.5em}{}
\titleformat{\paragraph}[runin]
  {\bfseries\color{SFSlate}}{}{0pt}{}[.]
\titlespacing*{\section}{0pt}{2.2ex plus .5ex}{1.2ex}
\titlespacing*{\subsection}{0pt}{1.8ex plus .4ex}{0.8ex}
\titlespacing*{\subsubsection}{0pt}{1.5ex plus .3ex}{0.6ex}
\titlespacing*{\paragraph}{0pt}{1.1ex}{0.65em}

\renewcommand{\headrulewidth}{0.3pt}
\renewcommand{\headrule}{\raisebox{6pt}[0pt][0pt]{\hbox to\headwidth{\color{SFNavy}\leaders\hrule height \headrulewidth\hfill}}}

\newcommand{\papertitle}{SocietyFold: Adaptive Multi-Scale Simulation with a Social World Model}
\newcommand{\correspondglyph}{\BeginAccSupp{method=hex,unicode,ActualText=2709}\textcolor{SFBlue}{\Letter}\EndAccSupp{}}
\newcommand{\correspondmark}{\raisebox{0.8ex}{\scriptsize\correspondglyph}}
\newcommand{\institutionlogos}{\makebox[\headwidth][c]{\begin{tabular}{@{}c*{5}{@{\hspace{0.17in}}c}@{}}
  \raisebox{-0.5\height}{\includegraphics[height=0.405in]{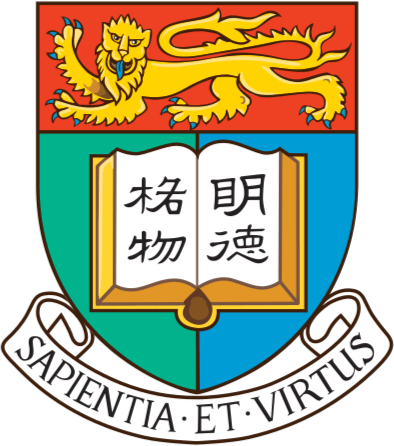}} &
  \raisebox{-0.5\height}{\includegraphics[height=0.352in]{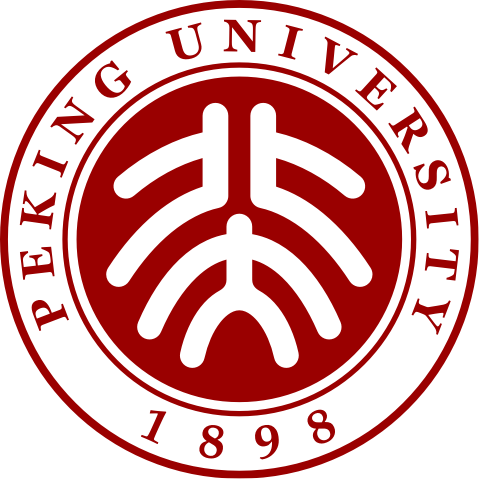}} &
  \raisebox{-0.5\height}{\includegraphics[height=0.352in]{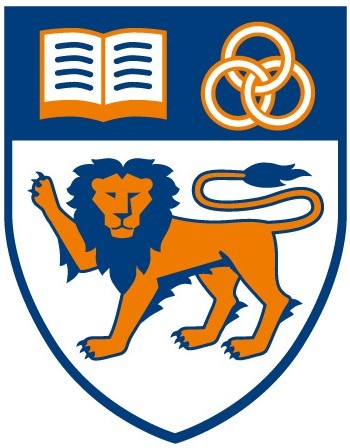}} &
  \raisebox{-0.5\height}{\includegraphics[height=0.352in]{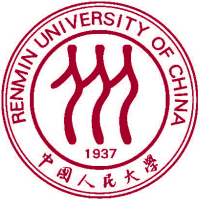}} &
  \raisebox{-0.5\height}{\includegraphics[height=0.352in]{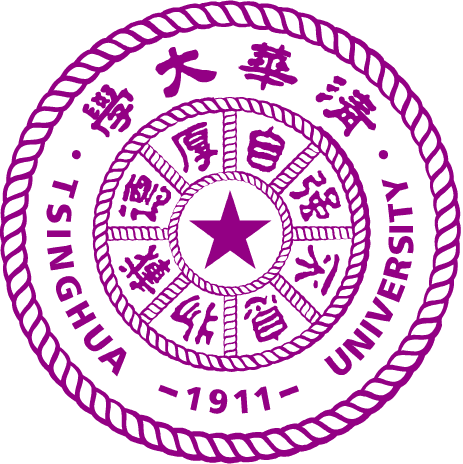}} &
  \raisebox{-0.5\height}{\includegraphics[height=0.352in]{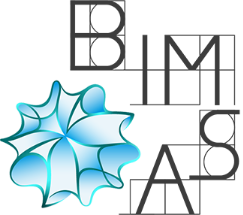}}
  \end{tabular}}}

\fancypagestyle{firstpage}{\fancyhf{}\fancyhead[C]{\raisebox{3.3pt}{\institutionlogos}}\fancyfoot[R]{\footnotesize\color{SFSlate}\thepage}\renewcommand{\headrulewidth}{0.3pt}\renewcommand{\headrule}{\hbox to\headwidth{\color{SFNavy}\leaders\hrule height \headrulewidth\hfill}}}

\AtBeginDocument{\lefthyphenmin=2\relax\righthyphenmin=3\relax}
\newcommand{\settingname}[1]{\mbox{\textsc{#1}}}
\newcommand{\scalename}[1]{\settingname{#1}}
\newcommand{\adaptive}{\settingname{Adaptive}}
\newcommand{\societyfold}{\mbox{\textsc{SocietyFold}}}
\newcommand{\tracetree}{\mbox{\textsc{Trace-Tree}}}
\newcommand{\leadheading}[1]{\paragraph{#1}}
\newcommand{\micro}{\textup{\textsc{Micro}}}
\newcommand{\group}{\textup{\textsc{Group}}}
\newcommand{\macro}{\textup{\textsc{Macro}}}
\newcommand{\closure}{Predictive Closure}
\newcommand{\down}{\ensuremath{\downarrow}}
\newcommand{\up}{\ensuremath{\uparrow}}
\newcommand{\groupedhead}[1]{\multirow[c]{2}{*}[\dimexpr(-\aboverulesep-\cmidrulewidth-\belowrulesep)/2\relax]{#1}}
\makeatletter
\newcommand{\resultband}{\noalign{\color[HTML]{E8F3FC}\dimen@=\dimexpr\ht\@arstrutbox+\dp\@arstrutbox\relax
  \hrule height\dimen@\vskip-\dimen@}}
\makeatother
\newcommand{\scaleheading}[1]{{\fontsize{9}{10}\selectfont\begin{tabular}[c]{@{}c@{}}#1\end{tabular}}}

\begin{document}
\onecolumn
\thispagestyle{firstpage}
\vspace*{-1.2em}
\begin{center}
{\fontsize{17.8}{21}\selectfont\bfseries\color{SFNavy}
\mbox{SocietyFold: Adaptive Multi-Scale Simulation}\\[-0.05em]
\mbox{with a Social World Model}\par}
\vspace{0.9em}
{\large
Yuqi Chen\textsuperscript{1}\correspondmark
\quad Sixuan Li\textsuperscript{2}
\quad Qinglin He\textsuperscript{3}
\quad Xueai Li\textsuperscript{1}
\quad Henry Hengyuan Zhao\textsuperscript{4}\\[0.35em]
Arden Sun\textsuperscript{3}
\quad Sijie Hu\textsuperscript{1}
\quad Zhan Lin\textsuperscript{5}
\quad Yunfeng Cai\textsuperscript{7}
\quad Bin Zhu\textsuperscript{7}
\quad Zhiwu Chen\textsuperscript{1}\correspondmark
\quad Ying Li\textsuperscript{6,7}\correspondmark\par}
\vspace{0.65em}
{\small\color{SFSlate}
\textsuperscript{1}The University of Hong Kong
\quad \textsuperscript{2}Peking University
\quad \textsuperscript{3}Independent Researcher\\[-0.05em]
\textsuperscript{4}National University of Singapore
\quad \textsuperscript{5}Renmin University of China
\quad \textsuperscript{6}Tsinghua University\\[-0.05em]
\textsuperscript{7}Beijing Institute of Mathematical Sciences and Applications\par}
\vspace{0.55em}
{\small
\href{mailto:chenyuqi@hku.hk}{chenyuqi@hku.hk}
\quad
\href{mailto:zhiwu.chen@hku.hk}{zhiwu.chen@hku.hk}
\quad
\href{mailto:liying0928@tsinghua.edu.cn}{liying0928@tsinghua.edu.cn}\par}
\vspace{0.55em}
{\footnotesize \correspondglyph\ Corresponding authors\par}
\end{center}

\vspace{0.45em}
\noindent\colorbox{SFPale}{\parbox{\dimexpr\textwidth-2\fboxsep\relax}{\vspace{0.05em}
\begin{abstract}
Must a large language model (LLM) reason about every individual to simulate a society accurately?
We find that learning to predict individual actions can improve collective forecasts, yet accurate social simulation does not require reasoning about every individual.
We introduce \societyfold{}, which preserves individual interactions while adapting the scale of prediction.
We train a unified social world model using Cross-Scale Social Reasoning (CSSR), a bottom-up approach that aggregates individual actions into group and population counts.
During top-down inference, collective forecasts guide selective reasoning about who acts.
We build \tracetree{} from public social media records, linking 10,000 information cascades to a network of 22.1 million accounts.
Joint fine-tuning outperforms single-scale training at all three scales.
Under individual inference, our trained model, \mbox{SocietyFold-4B}, reduces mean absolute error (MAE) in next-generation share counts by 29.4\% relative to the best zero-shot result among nine general-purpose LLMs.
Across all 11 topics and five language groups, \societyfold{} achieves lower prediction error than two efficient simulation baselines using the same model.
By switching from individual to adaptive inference, we reduce MAE in final cascade size by 61\% and token consumption by 93.4\%.
\end{abstract}
\vspace{0.45em}}}\par
\vspace{2em}
\noindent\begin{minipage}{\textwidth}
\captionsetup{type=figure}
\centering
\includegraphics[width=\linewidth]{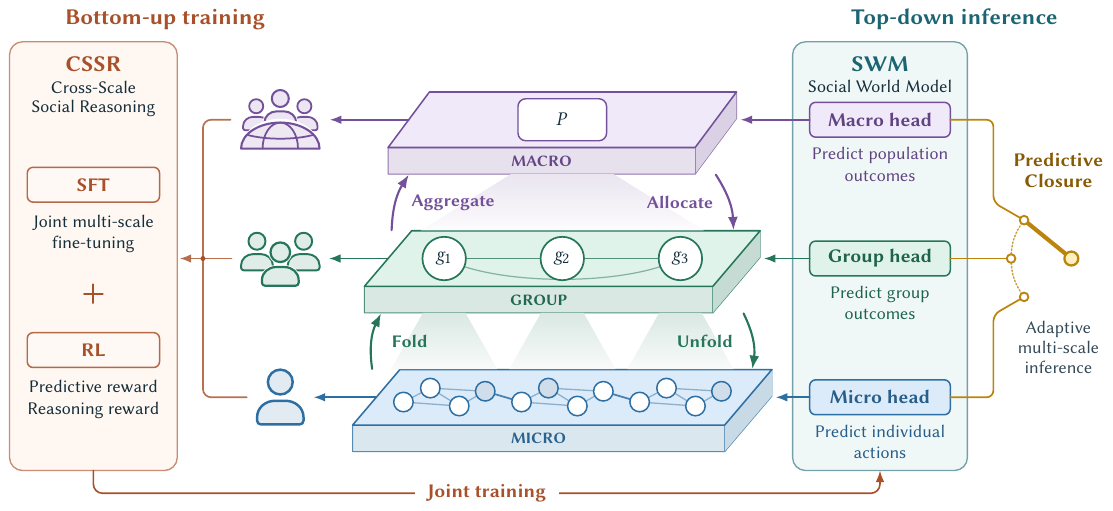}
\caption{Training and inference in \textsc{SocietyFold}. Cross-scale social reasoning (CSSR) trains a unified social world model (SWM) from the bottom up, deriving targets at three scales from the same observed transitions. Top down, the simulator combines collective forecasts, allocates participation across groups and selects individual actors. The switch shows how this allocation determines which groups need individual inference.}
\label{fig:sf-framework}
\end{minipage}\par

\twocolumn
\section{Introduction}
\label{sec:intro}

Agent-based simulation studies how collective behavior emerges from interactions among individuals \citep{schelling1971dynamic,epstein1999agent}.
Large language models (LLMs) allow agents to interpret the same event in light of their own histories, relationships, and goals \citep{park2023generative,anthis2025llm}.
A common approach is to query an LLM for each agent's next action and aggregate the results \citep{li2024econagent,yang2025twinmarket}.
The individual then serves as both the \emph{unit of interaction} and the \emph{unit of prediction}.
However, querying every agent at each step is costly \citep{zheng2026aps} and does not necessarily yield the most accurate collective forecast \citep{li2026publicopinion}.

Social dynamics are inherently multiscale.
Existing simulators reduce costs by grouping similar agents \citep{zhang2025gas3} or querying only a subset \citep{zheng2026aps,zhou2026gasim}.
The choice of scale can also affect predictive accuracy.
Individual action probabilities determine expected participation, but the distribution of participation counts also depends on how decisions covary.
Shared information and social norms can induce dependencies that are easier to capture at coarser scales \citep{simon1961aggregation,hoel2013quantifying}.

Individual actions and collective outcomes reflect the same social process at different scales.
A social world model (SWM) predicts how that process unfolds through interactions and events.
Prior work targets individual actions \citep{zhou2026socialworld} or collective beliefs \citep{yu2026building}.
Fine-tuning can improve behavioral prediction \citep{kolluri2025finetuning}.
We hypothesize that these gains can transfer across scales.

Testing whether adaptive inference improves simulation fidelity requires real-world observations.
Several studies measure agreement with a full individual simulation \citep{guan2025earthscale,xu2026toposim,zheng2026aps}.
However, agreement with an individual-level simulation does not guarantee fidelity to real-world behavior.
Observed trajectories let us test both how accurately a simulator predicts the next step and how faithfully it reproduces collective dynamics over time.

To address these challenges, we introduce \societyfold{} (Figure~\ref{fig:sf-framework}).
By combining bottom-up training with top-down inference, the framework adapts the scale of prediction while keeping the individual as the unit of interaction.

\noindent Our contributions are threefold.

\begin{itemize}
\item \textbf{Framework.} We model the same social process at three scales by predicting individual actions (\scalename{Micro}), group outcomes (\scalename{Group}), and population outcomes (\scalename{Macro}).
\societyfold{} combines collective forecasts to determine which individual decisions require further reasoning.
In our information diffusion experiments, it reduces mean absolute error (MAE) by 7.0\% relative to the best fixed scale.
\item \textbf{Training.} We develop Cross-Scale Social Reasoning (CSSR) to train a unified SWM.
CSSR derives aligned targets from the same observed actions and guides reasoning along three shared psychological dimensions.
We find evidence of cross-scale transfer.
Joint fine-tuning outperforms single-scale specialists at every scale, reducing population-level negative log-likelihood (NLL) by 10.75\%.
\item \textbf{Dataset.} We build \tracetree{} for training and evaluation, linking 10,000 real-world information cascades to the social ties and activity histories of 22.1 million accounts.
We will make the data available for research use.
\end{itemize}

Our results show that adapting the scale of prediction can improve both accuracy and efficiency while preserving the individual interactions from which collective behavior emerges.
\space
\section{The \textsc{SocietyFold} Framework} \label{sec:sf-framework}

Individual actions uniquely determine group and population counts, but the same counts can arise from different sets of actors. \societyfold{} exploits this asymmetry in two directions (Figure~\ref{fig:sf-framework}). Bottom-up training derives aligned targets across scales from the same observed actions. In top-down inference, collective forecasts constrain the possible sets of actors and determine where individual reasoning is needed.

Each training example takes the form \((x^{(s)}, z^{(s)}, o^{(s)})\), where \(s\) denotes the prediction scale (\scalename{Micro}, \scalename{Group}, or \scalename{Macro}). Section~\ref{sec:sf-scales} describes these scales in detail. We obtain the input \(x^{(s)}\) and the ground-truth outcome \(o^{(s)}\) directly from real-world data. We provide the input \(x^{(s)}\) and the ground-truth outcome \(o^{(s)}\) to an external LLM, which generates \(z^{(s)}\), a structured psychological analysis of the observed behavior.
Section~\ref{sec:sf-cssr} describes how we generate \(z^{(s)}\).

\subsection{Modeling Social Dynamics at Three Scales} \label{sec:sf-scales}

\scalename{Micro} (agent level). The input \(x_i^{\mathrm{micro}}\) includes agent \(i\)'s profile, past actions, and interaction history, as well as social ties when network data are available. The outcome \(o_i^{\mathrm{micro}}\) records the agent's choice among the available actions. In our general framework, the form of \(x_i^{\mathrm{micro}}\) and \(o_i^{\mathrm{micro}}\) varies by application.

\scalename{Group} (community level). The input \(x_m^{\mathrm{group}}\) includes the size and composition of group \(m\), summaries of members' past actions and interactions, and profiles of representative members. For a given action, the ground-truth outcome \(o_m^{\mathrm{group}}\) records how many of the \(n_m\) group members took that action.

\scalename{Macro} (population level). The input \(x^{\mathrm{macro}}\) summarizes the size and composition of the population, past activity across groups, and the history of the current event. For a given action, the ground-truth outcome \(o^{\mathrm{macro}}\) records the total number of agents who took that action across all groups.

\subsection{Cross-Scale Social Reasoning} \label{sec:sf-cssr}

In Cross-Scale Social Reasoning (CSSR), we structure the psychological analysis \(z^{(s)}\) around the same three dimensions at all scales, drawing on prior work on personal relevance, group norms, and behavioral thresholds \citep{cosme2025sharing,terry1996norms,granovetter1978threshold}. Each dimension manifests differently at the individual, group, and population levels \citep{chan1998composition}.

\emph{Resonance} captures the relevance of an event to individual interests and prior experience. At broader scales, it concerns the overlap of interests within groups and the breadth of an event's appeal across groups.

\emph{Norms and public persona} concern how an action aligns with an individual's public identity and the expectations of others. At collective scales, the model considers the extent of normative consensus within groups and differences in expectations across groups.

\emph{Thresholds and tendencies} characterize the conditions under which individual dispositions translate into action. The distribution of these thresholds shapes how participation within groups and across the population responds to changes in the social context.

Natural language demonstrations guide the analysis, and observed actions provide the targets for learning behavioral distributions. Section~\ref{sec:sf-training} describes joint training and tests for cross-scale transfer. Table~\ref{tab:prompts} summarizes what each dimension captures at the \scalename{Micro}, \scalename{Group}, and \scalename{Macro} scales.

\subsection{Adaptive Multi-Scale Inference} \label{sec:sf-inference}

\noindent
At each step, \societyfold{} partitions the population into disjoint groups. It first predicts how many agents act overall and in each group, then determines which members of each group act. For a given action, one \macro{} query yields a distribution \(P^{\mathrm{macro}}\) over the total number of participants. For each group \(m\), we obtain the count distribution \(P_m^{\mathrm{group}}\) with one \group{} query. For a group of one, we use the member's \micro{} forecast directly.

\emph{How many agents act?} We estimate the total count distribution directly with \macro{} and indirectly by aggregating \(P_m^{\mathrm{group}}\). Predictive Closure combines this forecast with \(P^{\mathrm{macro}}\), adjusting their relative weights to reflect population structure and forecast uncertainty (Appendix~\ref{app:closure}, Eqs.~\eqref{eq:continuation}--\eqref{eq:weight}). We draw the total \(o^{\mathrm{macro}}\) once from the combined distribution.

\emph{How many act in each group?} Independent draws from the group forecasts \(P_m^{\mathrm{group}}\) could sum to a different total. We therefore sample the group counts jointly under two constraints.
\[
  \sum_m o_m^{\mathrm{group}}=o^{\mathrm{macro}},
  \qquad 0\leq o_m^{\mathrm{group}}\leq n_m.
\]
\noindent
Shared sources can induce correlated responses across groups. To limit double counting of their influence, we adjust each group's forecast before assigning a probability to its proposed count. We sample a feasible allocation in proportion to the product of these probabilities (Appendix~\ref{app:closure}, \emph{Conditional sampling}).

\emph{Who acts?} Only groups with partial participation require further individual reasoning. Selective \micro{} prioritizes likely participants. For a fixed group count, it queries fewer members when the probability is concentrated among a few candidates. We refine the queried members' estimates with their \micro{} forecasts, then sample exactly \(o_m^{\mathrm{group}}\) participants from the entire group, including unqueried members (Appendix~\ref{app:closure}, \emph{Conditional sampling}).

\societyfold{} thus adapts the scale of prediction while preserving the individual as the unit of interaction.
\section{The \textsc{Trace-Tree} Dataset}
\label{sec:trace-tree}

Social simulations must ultimately be evaluated against real-world behavior.
Information diffusion is particularly well suited to this purpose because it is both empirically observable and inherently multi-scale.
Individual decisions collectively determine the extent of diffusion, while the identities and network positions of those who act shape subsequent interactions.
Evaluating such dynamics requires both observed behavioral trajectories and the underlying social environment.

We construct \mbox{\textsc{Trace-Tree}}, a large-scale dataset and simulation environment comprising two interconnected layers.
The \emph{social environment layer} reconstructs the network and activity histories of 22.1 million accounts, while the \emph{information diffusion layer} captures 10,000 real-world information cascades.
Together, they support cross-scale learning and the evaluation of dynamically evolving simulations.

\subsection{Social Environment}
\label{sec:trace-environment}

From public records of a large social media platform, we reconstruct over one billion directed follow ties among 22.1 million accounts.
We identify communities by maximizing modularity.
We link topic labels for tens of millions of distinct texts to timestamped interactions to reconstruct users' interests and engagement with individual sources.
User profiles also include public biographies and prior posts.

Large-scale public social media datasets rarely record which posts appear in each user's feed \citep{liu2021impression,chouaki2024news}.
\tracetree{} reconstructs a \emph{candidate audience} at each generation by combining follow ties with timestamped activity.
Candidates must have followed a current source before publication and been active within 24 hours after publication.
We simulate diffusion conditional on audience availability, using activity in this window as a proxy.
Starting with the original author, we apply the same rule to each generation of observed or simulated sharers.
The simulator can thus reconstruct the next audience even when a simulated cascade follows a path absent from the reference tree.

\subsection{Information Diffusion}
\label{sec:trace-diffusion}

From this social environment, we select 10,000 real-world information cascades spanning 45 languages and 11 topics.
We reconstruct the first 24 hours of each cascade as a tree rooted at the original post. Where the source of a repost is missing, we infer it from earlier shares, follow ties, and prior interactions.

We use the earliest 7,000 posts for training, the next 1,500 for validation, and the final 1,500 for testing.
The test set has larger audiences and more sharing events than the validation set.
This shift lets us test how well models and simulation methods generalize to larger audiences and more active cascades.

We pair each \emph{cascade prefix} (the tree through a given generation) with the next candidate audience.
Across 22,021 prefixes, this yields 1.1 million individual decision opportunities.
We group candidates by upstream sources, network communities, and prior interests. The same observed actions yield aligned targets for CSSR at all three scales.
We record each individual's combination of sharing, replying, and liking (\textsc{Micro}), count each combination within groups (\textsc{Group}), and count distinct sharers across the audience (\textsc{Macro}).

With \mbox{\textsc{Trace-Tree}}, we can simulate how a post spreads through the reconstructed social network.
The reference tree for the same post lets us compare simulated and observed diffusion both generation by generation and across the entire cascade.
\section{Training the Social World Model}
\label{sec:sf-training}

We train SocietyFold-4B with CSSR on \tracetree{}. All three scales share a Qwen3.5-4B backbone and one LoRA adapter \citep{hu2021lora}. Each prompt pairs the post with a reader profile (\micro{}), a group summary and representative profiles (\group{}), or the cascade prefix and audience size and composition (\macro{}). Each scale's readout maps the final hidden state of the generated analysis to an outcome distribution.

\begin{table*}[!t]
  \centering
  \footnotesize
  \setlength{\tabcolsep}{1.5pt}
  \renewcommand{\arraystretch}{1.08}
  \begin{tabular*}{\linewidth}{@{}l@{\extracolsep{\fill}}rrrrrrrr@{}}
  \toprule
  Stage &\multicolumn{2}{c}{\scalename{Micro}}&\multicolumn{2}{c}{\scalename{Group}}&\multicolumn{2}{c}{\scalename{Macro}}&\multicolumn{2}{c}{\adaptive{}}\\
  \cmidrule(lr){2-3}\cmidrule(lr){4-5}\cmidrule(lr){6-7}\cmidrule(l){8-9}
  & NLL$\downarrow$&AUPRC$\uparrow$& NLL$\downarrow$&AUPRC$\uparrow$& NLL$\downarrow$&AUPRC$\uparrow$&Log-CRPS$\downarrow$&AUPRC$\uparrow$\\
  \midrule
  Frozen & 0.625 & 5.877 & 0.634 & 47.723 & 1.495 & 82.214 & 0.173 & 83.213 \\
SFT & 0.619 & 9.086 & 0.609 & 51.082 & 1.412 & 84.482 & 0.164 & 85.004 \\
\resultband
SFT + GRPO & \textbf{0.613} & \textbf{10.434} & \textbf{0.608} & \textbf{52.700} & \textbf{1.359} & \textbf{86.022} & \textbf{0.162} & \textbf{86.362} \\
  \bottomrule
  \end{tabular*}
  \caption{Test performance across training stages. AUPRC (\%) measures individual sharing (\scalename{Micro}), any sharing within a group (\scalename{Group}), and continued diffusion (\scalename{Macro} and \adaptive{}).
At every stage, the scale-specific readouts use the final hidden state of the generated analysis.
See Appendix~\ref{app:metrics} for metrics.}
  \label{tab:sf-training-stages}
\end{table*}

\subsection{Two-Stage Training}
\label{sec:sf-two-stage-training}

\leadheading{Supervised fine-tuning (SFT)} We use a teacher model, \mbox{DeepSeek-V4.1-Flash}, to demonstrate how to analyze behavior along the three dimensions defined in Section~\ref{sec:sf-cssr} (Table~\ref{tab:prompts}). We begin with a \micro{}-only warm-up, then train jointly at all three scales. Only the loss on the teacher's analysis updates the shared adapter. We then freeze the language model and fit each readout to observed behavior.

\leadheading{Reinforcement learning (RL)} We use group relative policy optimization (GRPO) with two rewards \citep{shao2024deepseekmath}.
First, the predictive reward is the log-likelihood of the observed outcome given a candidate analysis, computed by the frozen SFT model and its scale-specific readout.
Second, \mbox{DeepSeek-V4.1-Flash} assigns a reasoning reward based on how well the analysis explains the outcome in its social context.
We standardize each reward across analyses of the same input and average the scores.
We sample eight analyses for each of 46,080 inputs over 90 GRPO rounds totaling 720 optimizer steps.

At each stage, we fit readouts and fusion parameters on training posts and freeze them for evaluation.
We report negative log-likelihood (NLL) and area under the precision--recall curve (AUPRC) at each scale. We score next-generation share count distributions using the continuous ranked probability score on a logarithmic scale (Log-CRPS) \citep{gneiting2007strictly,bosse2023scoring}.
Learning to generate social analyses improves both test metrics at all three scales and under adaptive inference. GRPO further improves all eight scores (Table~\ref{tab:sf-training-stages}).

\begin{figure}[!t]
  \centering
  \includegraphics[width=\linewidth]{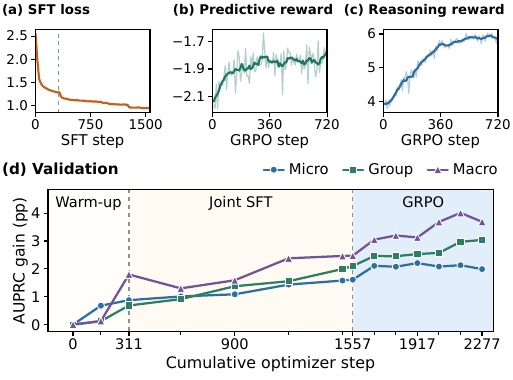}
  \caption{Training dynamics of SocietyFold-4B. (a) SFT loss. (b, c) GRPO rewards recorded every eight steps.
Thick lines show seven-point moving averages. (d) Gains in continuation AUPRC (percentage points) over each scale's frozen baseline on the same 3,084 validation prefixes with candidates.
We refit each readout on its own scale's labels at every checkpoint.}
  \label{fig:sf-training-dynamics}
\end{figure}

\subsection{Cross-Scale Transfer}
\label{sec:sf-cross-scale-transfer}

\leadheading{Joint versus single-scale training} With the same backbone, LoRA configuration and token budget, joint SFT outperforms each specialist on both test metrics (Table~\ref{tab:sf-training-transfer}, Appendix~\ref{app:training}). The largest NLL gain is at \macro{}.

\begin{table}[!ht]
\centering\footnotesize
\setlength{\tabcolsep}{1.8pt}
\renewcommand{\arraystretch}{1.10}
\begin{tabular*}{\columnwidth}{@{\extracolsep{\fill}}lrrrr}
\toprule
\groupedhead{Scale} & \multicolumn{2}{c}{Single-scale SFT} & \multicolumn{2}{c}{Joint SFT} \\
\cmidrule(lr){2-3}\cmidrule(l){4-5}
& NLL\down & AUPRC\up & NLL\down & AUPRC\up \\
\midrule
\micro{} & 0.625 & 9.010 & \textbf{0.619} & \textbf{9.086} \\
\group{} & 0.618 & 49.019 & \textbf{0.609} & \textbf{51.082} \\
\macro{} & 1.582 & 82.480 & \textbf{1.412} & \textbf{84.482} \\
\bottomrule
\end{tabular*}
\caption{Single-scale vs.\ joint SFT on the test set. Each specialist and the joint SocietyFold-4B model use 191.2 million training tokens. Metrics follow Table~\ref{tab:sf-training-stages}.}
\label{tab:sf-training-transfer}
\end{table}

\leadheading{\micro{} warm-up} After 311 steps on individual examples alone, validation AUPRC for continuation exceeds the frozen baseline by 0.69 percentage points at \group{} and 1.80 at \macro{} (Figures~\ref{fig:sf-training-dynamics}d and~\ref{fig:training}a). On unseen cascades, the model assigns higher likelihood to the teacher's \group{} and \macro{} analyses (Appendix~\ref{app:training}).

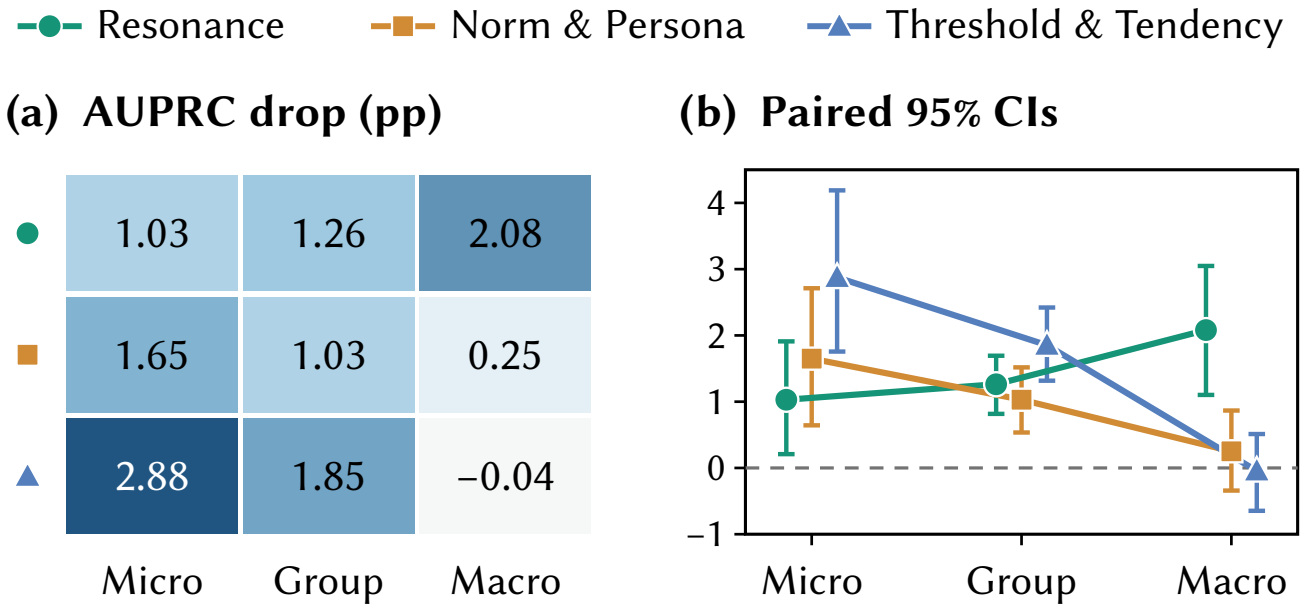
\begin{figure}[!ht]
  \centering
  \resizebox{\linewidth}{!}{\begin{tikzpicture}[x=1pt,y=1pt,inner sep=0pt,outer sep=0pt,
    font=\sffamily\fontsize{7.7}{8}\selectfont]
\definecolor{ar0}{HTML}{159477}
\definecolor{ar1}{HTML}{D18B35}
\definecolor{ar2}{HTML}{557FBC}
\definecolor{armid}{HTML}{8EC0DC}
\definecolor{arlight}{HTML}{F6FAFB}
\definecolor{ardark}{HTML}{164B79}
\definecolor{arneg}{HTML}{FAE8D6}
\newcommand{\armarker}[2]{\begin{scope}[shift={#1},fill=ar#2,draw=white,line width=.42pt]
    \ifcase#2
      \filldraw (0,0) circle[radius=2.18pt];
    \or
      \filldraw (-2,-2) rectangle (2,2);
    \or
      \filldraw (0,2.55) -- (-2.47,-1.94) -- (2.47,-1.94) -- cycle;
    \fi
  \end{scope}}
\foreach \x/\k/\labeltext in {8/0/Resonance,72/1/Norm \& Persona,151/2/Threshold \& Tendency}{
  \draw[ar\k,line width=1.08pt] (\x-5.8,104) -- (\x+5.8,104);
  \armarker{(\x,104)}{\k}
  \node[anchor=base west,font=\sffamily\fontsize{7.8}{8}\selectfont] at (\x+8.4,101.8) {\labeltext};
}
\begin{scope}[every node/.style={anchor=base west,font=\sffamily\bfseries\fontsize{8.25}{9}\selectfont}]
  \node at (0,86) {(a)\enspace AUPRC drop (pp)};
  \node at (122,86) {(b)\enspace Paired 95\% CIs};
\end{scope}
\newcommand{\analysiscell}[6]{\pgfmathsetmacro{\lightweight}{min(100,abs(#3)*100/1.5)}
  \pgfmathsetmacro{\darkweight}{max(0,min(100,(#3-1.5)*100/1.5))}
  \pgfmathsetmacro{\negweight}{min(100,abs(#3)*200)}
  \ifdim #3pt<0pt\colorlet{arcell}{arneg!\negweight!arlight}\else\ifdim #3pt<1.5pt\colorlet{arcell}{armid!\lightweight!arlight}\else\colorlet{arcell}{ardark!\darkweight!armid}\fi\fi
  \ifdim #3pt>2.35pt\colorlet{artext}{white}\else\colorlet{artext}{black}\fi
  \fill[arcell] (11+32*#1,56-22*#2) rectangle ++(31,21);
  \node[artext,font=\sffamily\fontsize{8.4}{9}\selectfont] at (26.5+32*#1,66.5-22*#2) {#4};
  \pgfmathsetmacro{\xp}{146+38*#1+4.6*(#2-1)}
  \coordinate (p#1#2) at (\xp,{12+(1+#3)*12});
  \coordinate (lo#1#2) at (\xp,{12+(1+#5)*12});
  \coordinate (hi#1#2) at (\xp,{12+(1+#6)*12});
}
\analysiscell{0}{0}{1.02935843}{1.03}{0.20842698}{1.91015340}
\analysiscell{0}{1}{1.64960034}{1.65}{0.64323861}{2.71195562}
\analysiscell{0}{2}{2.87591393}{2.88}{1.75652161}{4.18916448}
\analysiscell{1}{0}{1.26305898}{1.26}{0.81609176}{1.69348460}
\analysiscell{1}{1}{1.02983025}{1.03}{0.53489835}{1.51793061}
\analysiscell{1}{2}{1.85300135}{1.85}{1.31677818}{2.42106322}
\analysiscell{2}{0}{2.08072836}{2.08}{1.10204443}{3.04835838}
\analysiscell{2}{1}{0.25130924}{0.25}{-0.34146352}{0.86654328}
\analysiscell{2}{2}{-0.04403891}{\textminus{}0.04}{-0.64680487}{0.51183569}
\foreach \k in {0,1,2}{\armarker{(4,66.5-22*\k)}{\k}}
\draw[black,line width=.56pt] (134,12) rectangle (234,78);
\draw[black!55,line width=.58pt,dash pattern=on 2.5pt off 2pt] (134,24) -- (234,24);
\foreach \v in {-1,0,1,2,3,4}{
  \draw[line width=.49pt] (134,24+12*\v) -- ++(-2,0)
    node[left=1.6pt,font=\sffamily\fontsize{7.35}{8}\selectfont] {\ifnum\v<0\textminus1\else\v\fi};
}
\foreach \i/\s in {0/Micro,1/Group,2/Macro}{
  \node[anchor=base] at (26.5+32*\i,1.2) {\s};
  \draw[line width=.49pt] (146+38*\i,12) -- ++(0,-2);
  \node[anchor=base] at (146+38*\i,1.2) {\s};
  \foreach \k in {0,1,2}{
    \draw[ar\k,line width=.8pt] (lo\i\k) -- (hi\i\k);
    \foreach \bound in {lo,hi}{
      \draw[ar\k,line width=.8pt] (\bound\i\k) ++(-1.5,0) -- ++(3,0);
    }
  }
}
\foreach \k in {0,1,2}{
  \draw[ar\k,line width=1.12pt] (p0\k) -- (p1\k) -- (p2\k);
}
\foreach \k in {0,1,2}{\foreach \i in {0,1,2}{\armarker{(p\i\k)}{\k}}}
\end{tikzpicture}}
  \caption{Reasoning across scales. (a) Validation AUPRC drop (pp) after replacing one dimension. (b) Paired 95\% bootstrap intervals.}
  \label{fig:analysis}
\end{figure}

\leadheading{Reasoning across scales} To examine which aspects of social reasoning matter for prediction at each scale, we replace the model's generated analysis with that of a matched example while keeping the original input fixed. After GRPO, replacing the full analysis lowers validation AUPRC at all three scales (Table~\ref{tab:analysis}). Replacing individual reasoning dimensions reveals a distinct pattern (Figure~\ref{fig:analysis}). As the scale increases, predictions become more sensitive to resonance and less sensitive to norms and behavioral thresholds. These findings suggest that different scales of prediction draw on different aspects of the same social context.

\section{Experiments}
\label{sec:sf-experiments}

We organize our experiments around three questions.
Can a trained social world model outperform general-purpose LLMs under individual inference (\S\ref{sec:sf-comparison})? Does adaptive inference improve on every fixed scale (\S\ref{sec:sf-multiscale})? How does \societyfold{} compare with full individual inference and existing efficient simulation baselines in fidelity~and~cost~(\S\ref{sec:sf-efficiency})?

\subsection{Tasks and Metrics}
\label{sec:sf-evaluation}

Our two tasks on \tracetree{} measure one-step accuracy given the observed history and multi-step fidelity when simulated actions shape later interactions and early errors can propagate.

\leadheading{Next-generation prediction (NGP)} Given the same observed prefix and candidate audience, each method forecasts how many candidates will repost or quote the original post. We report mean absolute error (MAE) overall and separately for steps with and without observed shares (Growth and Stop MAE). Log-CRPS scores the count distribution. AUPRC measures how well forecasts rank prefixes by continuation probability.

\leadheading{Free-running simulation (FRS)} We start from each original post and let simulated sharers determine the next audience until diffusion stops. We compare simulated and reference trees by final size (Size MAE), summed absolute differences in log generation sizes (Log-Gen-L1), mean pairwise path length (Wiener error), and branching structure (tree edit distance).

\subsection{Comparison Across Language Models}
\label{sec:sf-comparison}

Given the same individual contexts, SocietyFold-4B predicts next-generation share counts more accurately than all nine general-purpose LLMs evaluated zero-shot (Table~\ref{tab:sf-models}, Appendix~\ref{app:metrics}).

\begin{table}[!t]
  \centering
  \fontsize{9}{10}\selectfont
  \setlength{\tabcolsep}{2pt}
  \begin{tabular*}{\linewidth}{@{}l@{\extracolsep{\fill}}rrr@{}}
  \toprule
  Model & MAE$\downarrow$ &
  \begin{tabular}{@{}r@{}}Growth\\MAE$\downarrow$\end{tabular} &
  \begin{tabular}{@{}r@{}}Stop\\MAE$\downarrow$\end{tabular}\\
  \midrule
  Qwen3.5-0.8B & 22.399 & 59.004 & 7.326 \\
Qwen3.5-2B & 22.362 & 58.869 & 7.358 \\
Qwen3.5-4B & 17.607 & 47.082 & 5.722 \\
Qwen3.5-9B & 12.471 & 33.727 & 3.946 \\
Qwen3.5-27B & 4.136 & 11.368 & 1.329 \\
\midrule
DeepSeek-V4-Flash-0731 & 6.273 & 16.844 & 2.075 \\
Claude Haiku 5.5 & 3.078 & 8.794 & 0.804 \\
Gemini 3.5 Flash-Lite & 2.022 & 5.917 & 0.496 \\
GPT-6 Luna & 1.658 & 4.923 & 0.438 \\
\midrule
\resultband
SocietyFold-4B & \textbf{1.171} & \textbf{3.183} & \textbf{0.412} \\
  \bottomrule
  \end{tabular*}
  \caption{NGP across models on the test set. All models predict individual actions. Of 275,504 individual decision opportunities, we evaluate the 275,111 with a valid response from every model so that observed and predicted counts cover the same candidates.}
  \label{tab:sf-models}
\end{table}

All nine zero-shot models overpredict sharing, with totals ranging from 1.85 to 19.41 times the 8,025 observed sharing decisions. SocietyFold-4B predicts 9,640. Compared with GPT-6 Luna, the strongest zero-shot baseline, SocietyFold-4B reduces MAE by 29.4\% and Growth MAE by 35.3\%.

Across all four inference settings, SocietyFold-4B achieves higher continuation AUPRC with the original text than with a substitute matched by language and topic (Figure~\ref{fig:sf-text}).

\begin{table*}[!t]
  \centering
  \fontsize{9}{10}\selectfont
  \renewcommand{\arraystretch}{1.08}
  \setlength{\tabcolsep}{1.15pt}
  \newcommand{\sfcol}[1]{{\fontsize{8}{9.1}\selectfont\begin{tabular}{@{}c@{}}#1\end{tabular}}}
  \begin{tabular*}{\linewidth}{@{}c@{\extracolsep{\fill}\hspace{4pt}}lrrrrrr@{\hspace{4pt}}rrrrr@{}}
  \toprule
  \multicolumn{2}{@{}c}{\smash{\raisebox{-12pt}{Method}}} &
  \multicolumn{6}{c}{\textbf{Next-generation prediction (NGP)}} &
  \multicolumn{5}{c@{}}{\textbf{Free-running simulation (FRS)}}\\
  \cmidrule(lr){3-8}\cmidrule(l){9-13}
  & & \sfcol{MAE$\downarrow$} & \sfcol{Growth\\MAE$\downarrow$} &
  \sfcol{Stop\\MAE$\downarrow$} & \sfcol{Log-\\CRPS$\downarrow$} &
  \sfcol{AUPRC\\(\%)$\uparrow$} & \sfcol{Token\\ratio (\%)} &
  \sfcol{Log-\\Gen-L1$\downarrow$} & \sfcol{Size\\MAE$\downarrow$} &
  \sfcol{Wiener\\error$\downarrow$} & \sfcol{Tree\\edit$\downarrow$} &
  \sfcol{Token\\ratio (\%)}\\
  \midrule
  \multirow{3}{*}{\shortstack{GASim\\[1pt]\footnotesize\citep{zhou2026gasim}}} & Low & 1.369 & 2.994 & 0.772 & 0.253 & 83.682 & 9.871 & 3.242 & 24.859 & 1.038 & 27.581 & 7.869 \\
 & Medium & 1.321 & 2.897 & 0.743 & 0.246 & 83.812 & 19.386 & 3.225 & 24.583 & 1.037 & 27.277 & 15.634 \\
 & High & \underline{1.212} & \underline{2.711} & \underline{0.668} & \underline{0.230} & \underline{84.019} & 39.032 & \underline{3.132} & \underline{24.182} & \underline{1.013} & \underline{26.814} & 32.435 \\
\midrule
\multirow{3}{*}{\shortstack{APS\\[1pt]\footnotesize\citep{zheng2026aps}}} & Low & 1.262 & 3.435 & \underline{0.445} & 0.224 & 80.740 & 10.630 & \underline{1.483} & \underline{6.788} & \underline{0.674} & \underline{7.980} & 3.530 \\
 & Medium & 1.254 & 3.360 & 0.455 & 0.221 & 81.887 & 20.500 & 1.548 & 8.175 & 0.689 & 9.523 & 8.088 \\
 & High & \underline{1.214} & \underline{3.230} & 0.449 & \underline{0.211} & \underline{82.666} & 40.385 & 1.584 & 10.660 & 0.679 & 11.771 & 19.594 \\
\midrule
\multirow{4}{*}{\shortstack{SocietyFold\\[1pt](Ours)}} & \scalename{Micro} & 1.202 & 3.198 & 0.443 & 0.203 & 83.515 & 100.000 & 1.877 & 11.529 & 0.730 & 12.991 & 100.000 \\
 & \scalename{Group} & 0.940 & 2.440 & 0.387 & 0.176 & 85.023 & 9.370 & 1.338 & 4.692 & 0.666 & 5.341 & 3.147 \\
 & \scalename{Macro} & 1.137 & 2.739 & 0.537 & 0.184 & 86.022 & 1.391 & 1.453 & 5.371 & 0.698 & 5.976 & 0.666 \\
\resultband
 & \adaptive{} & \underline{\textbf{0.874}} & \underline{\textbf{2.334}} & \underline{\textbf{0.340}} & \underline{\textbf{0.162}} & \underline{\textbf{86.362}} & 17.978 & \underline{\textbf{1.276}} & \underline{\textbf{4.473}} & \underline{\textbf{0.640}} & \underline{\textbf{4.866}} & 6.629 \\
  \bottomrule
  \end{tabular*}
  \caption{Simulation performance and inference cost on the test set. All methods use SocietyFold-4B. Low, medium, and high budgets query 10\%, 20\%, and 40\% of each NGP audience (5\%, 10\%, and 20\% in FRS). Token ratios are relative to \micro{} (247.408M for NGP and 442.954M for FRS). \textbf{Bold} marks the best score overall. \underline{Underlining} marks the best within each method.}
  \label{tab:sf-sim}
\end{table*}

\subsection{Adaptive Multi-Scale Simulation}
\label{sec:sf-multiscale}

We vary the scale of inference for SocietyFold-4B. \scalename{Micro} samples each candidate's action independently. Given predicted counts, \scalename{Group} samples sharers uniformly within groups and \scalename{Macro} across the population. \adaptive{} combines these forecasts and selectively queries individuals to guide the choice of sharers (Section~\ref{sec:sf-inference}).
We average NGP count errors and token use over ten seeds and run one FRS rollout per post.

\scalename{Group} and \scalename{Macro} predict share count distributions more accurately than \scalename{Micro} on both splits (Tables~\ref{tab:sf-sim} and~\ref{tab:scales-val}). Among fixed scales, \scalename{Group} minimizes test MAE and Log-CRPS, while \scalename{Macro} best ranks cascades by continuation probability. The learned distributions also improve test Log-CRPS over binomials with the same expected number of sharers in each group (Appendix~\ref{app:training}).

\adaptive{} leads on all five NGP metrics on both splits, reducing test MAE by 7.0\% and Log-CRPS by 7.7\% relative to \scalename{Group}. For all five test metrics, paired 95\% bootstrap intervals favor \adaptive{} over the best fixed scale (Appendix~\ref{app:metrics}).

\begin{figure}[!t]
  \centering
  \includegraphics[width=\linewidth]{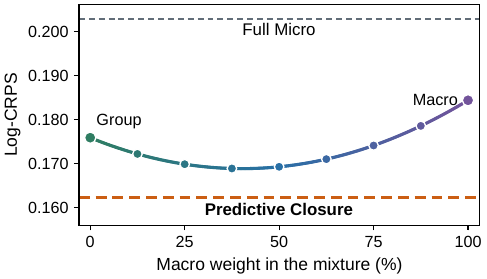}
  \caption{Fixed and adaptive fusion on the test set. The curve shows Log-CRPS for fixed mixtures of SocietyFold-4B's \scalename{Group} and \scalename{Macro} forecasts. Circles mark nine directly evaluated weights. Dashed lines show \scalename{Micro} (gray) and adaptive fusion (orange).}
  \label{fig:sf-fusion}
\end{figure}

Predictive Closure weights continuation probabilities and conditional count distributions separately for each audience. It reduces test Log-CRPS by 3.9\% even relative to the best fixed mixture chosen in hindsight (Figure~\ref{fig:sf-fusion}). Fusion also improves count forecasts at fixed continuation probability (Table~\ref{tab:ablation}).

\begin{figure}[!t]
  \centering
  \resizebox{0.735\linewidth}{!}{\input{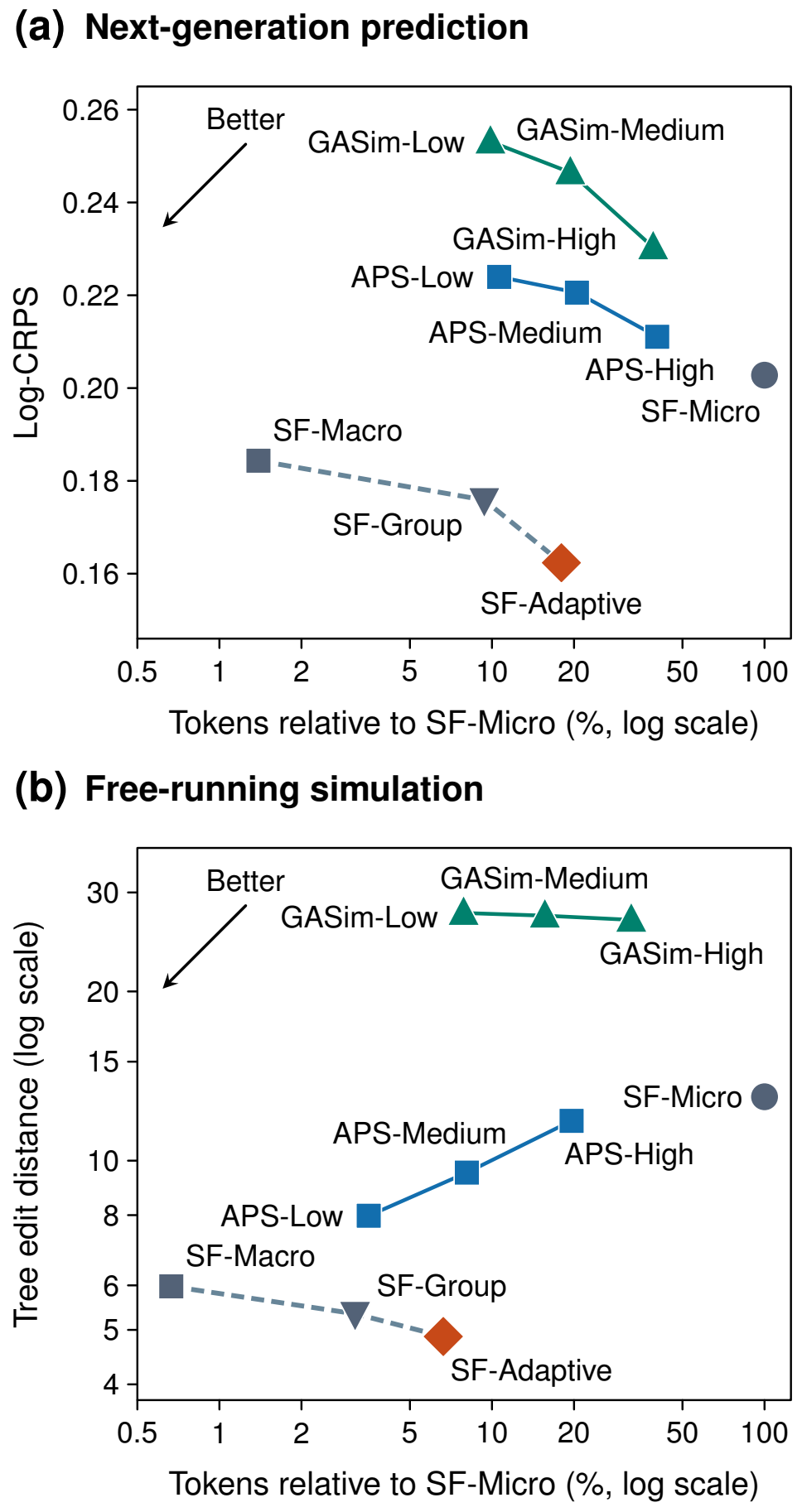}}
  \caption{Pareto frontiers of simulation fidelity and inference cost on the test set. Solid lines connect the low, medium, and high query budgets for APS and GASim from left to right (Table~\ref{tab:sf-sim}). Dashed lines trace the frontiers. SF denotes SocietyFold. All methods use SocietyFold-4B.}
  \label{fig:sf-pareto}
\end{figure}
\begin{figure*}[!t]
  \centering
  \resizebox{0.92\linewidth}{!}{\input{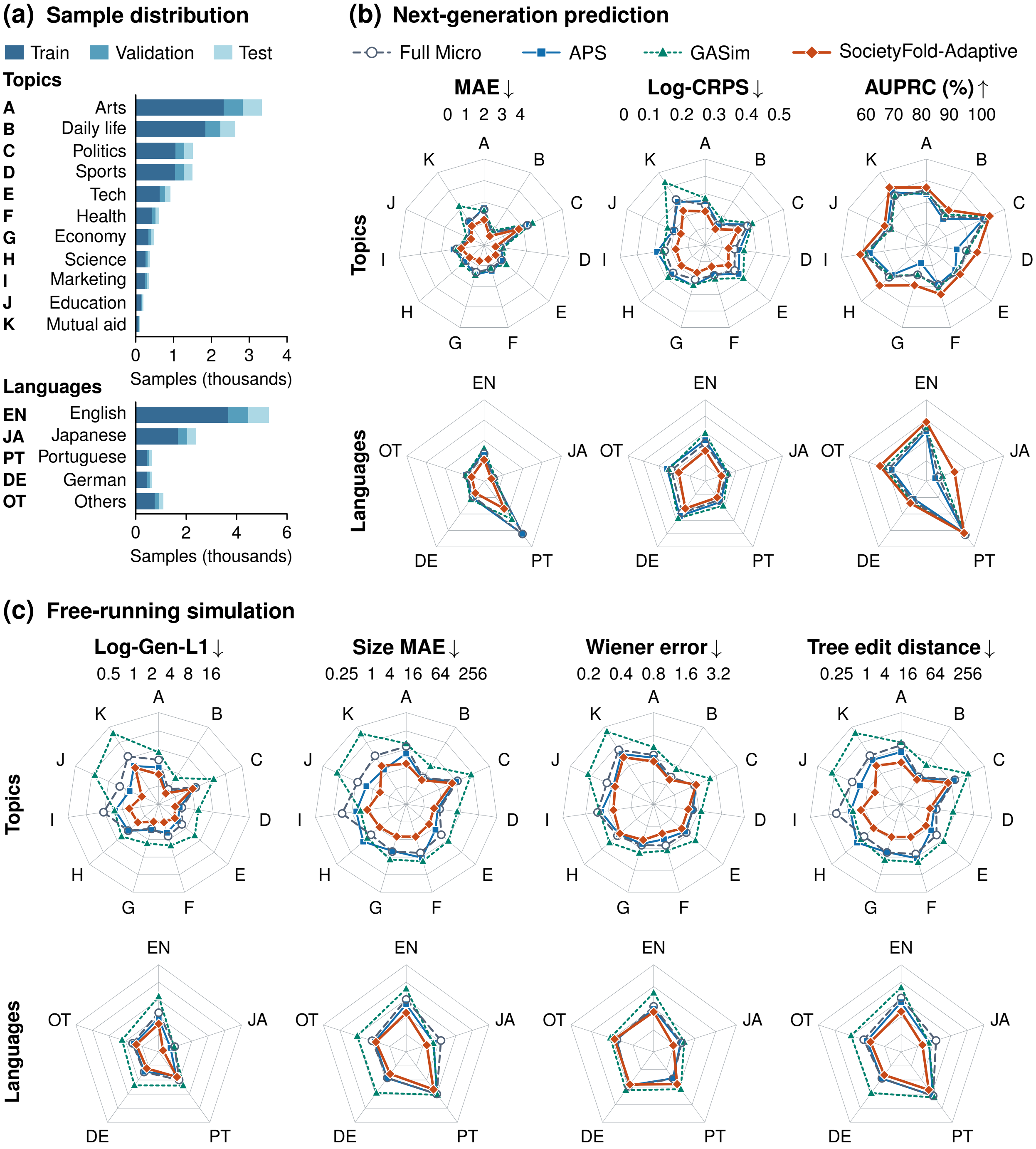}}
  \caption{Sample distribution and simulation performance by topic and language. (a) Topic and language counts use separate axes. Topics may overlap. OT pools all but the four most frequent languages. (b) NGP and (c) FRS on the test set. All four methods use SocietyFold-4B. We use the medium budgets for APS and GASim (Table~\ref{tab:sf-sim}) because their token ratios most closely match those of \adaptive{} on average across both baselines and tasks. Values increase outward on linear (NGP) and log (FRS) scales. Lower is better except for AUPRC.}
  \label{fig:sf-topics}
\end{figure*}

In FRS, \adaptive{} outperforms every fixed scale on all four metrics on both splits (Tables~\ref{tab:sf-sim} and~\ref{tab:scales-val}). On the test set, moving from \micro{} to \group{} reduces size MAE by 59.3\% and tree edit distance by 58.9\%. Relative to \group{}, \adaptive{} lowers these errors by 4.7\% and 8.9\%, respectively. Predicting participation at the group level thus captures most of the gain in simulation fidelity over independent sampling.

The value of individual reasoning depends on its role in a multi-scale simulation. Collective forecasts determine \emph{how many} share, and individual reasoning helps predict \emph{who}. At fixed group counts, Selective \micro{} correctly identifies 47.3\% more sharing events than uniform sampling in NGP (Appendix~\ref{app:metrics}). Under \closure{}, it uses 80.1\% fewer FRS tokens than Full \micro{} (size MAE \mbox{4.473 vs.\ 4.245}, Table~\ref{tab:participant-selection}).

\subsection{Simulation Fidelity and Efficiency}
\label{sec:sf-efficiency}

Among the configurations in Table~\ref{tab:sf-sim}, \macro{}, \group{}, and \adaptive{} form the Pareto frontiers for both tasks (Figure~\ref{fig:sf-pareto}). In FRS, \group{} achieves substantial gains in simulation fidelity using just 3.15\% of the tokens required by independent \micro{} simulation. Increasing this budget to 6.63\% with \adaptive{} further reduces size MAE by 4.7\% and tree edit distance by 8.9\%, bringing the overall reductions relative to \micro{} to 61.2\% and 62.5\%, respectively.

APS \citep{zheng2026aps} queries representatives and outliers. GASim \citep{zhou2026gasim} ranks users by neighborhood entropy. Both use our \micro{} prompts and readout (Appendix~\ref{app:metrics}). \adaptive{} has lower NGP Log-CRPS and FRS tree edit distance than both at all three budgets.

Higher APS budgets improve NGP Log-CRPS but increase FRS tree edit distance from 7.98 to 11.77 (Figure~\ref{fig:sf-pareto}b).
As APS queries more individuals, it approaches independent \micro{} simulation, which performs worse still (12.99).
In both cases, individual predictions determine \emph{how many} people share and \emph{who} shares.
By contrast, \societyfold{} uses collective forecasts to determine participation counts and individual reasoning to guide participant selection.
Together with our ablation in \S\ref{sec:sf-multiscale}, these results suggest that the value of individual reasoning depends not only on how many individuals are queried, but also on the role their predictions play in simulation.

\adaptive{} outperforms \micro{}, APS, and GASim on MAE, Log-CRPS, and tree edit distance across all 11 topics and five language groups (Figure~\ref{fig:sf-topics}).
\section{Related Work}
\label{sec:related-work}

\leadheading{LLM-based social simulation} LLMs enable agents to interpret events and recall interactions \citep{park2023generative,anthis2025llm}. Applications include economic decision-making \citep{li2024econagent,yang2025twinmarket}, social learning \citep{arghal2026steering}, and cultural norms \citep{pham2026liveculturebench}. Researchers fine-tune agents on experimental responses \citep{kolluri2025finetuning} or align personas with target populations \citep{hu2026population}. Evaluations use reference simulations \citep{guan2025earthscale,zheng2026aps}, experimental treatment effects \citep{ashokkumar2026large}, or network interactions \citep{ji2026graphia}. Our \tracetree{} dataset supports evaluation against observed behavior at each step and across entire cascades.

\leadheading{Multi-scale modeling} Classical work asks when aggregate variables suffice to describe a system's dynamics \citep{simon1961aggregation}. Group agents \citep{zhang2025gas3} and selective queries \citep{zheng2026aps,zhou2026gasim} reduce inference costs. In surveys, direct forecasts of response distributions can outperform aggregated individual predictions \citep{griefalbert2026emulate,li2026publicopinion}. Our \societyfold{} framework uses collective forecasts to determine where individual reasoning is needed while preserving individual interactions.

\leadheading{Social world model} World models predict how actions change an environment \citep{ha2018recurrent,hafner2025mastering}. A social world model represents a social system and predicts its evolution through interactions and external events. Its state can include individual beliefs and goals \citep{zhou2026socialworld} or collective expectations \citep{yu2026building}. Targets range from a partner's response \citep{pham2026anticipating} to group opinion distributions \citep{suh2025language}. Mean-field models link individual decisions to population dynamics \citep{mi2025mfllm,zhang2026coupling}, while diffusion models jointly predict the next participant and final cascade size \citep{yang2019multiscale,xu2025hyperidp}. Our CSSR method trains one model on aligned individual actions, group counts, and population totals for each transition.

\section{Conclusion}
\label{sec:conclusion}

Learning to predict individual actions can improve collective forecasts, yet reasoning about every individual need not yield the most faithful simulation. At a fixed token budget, the largest gains from joint training occur at the population level. On \tracetree{}, \societyfold{} achieves higher one-step accuracy and greater multi-step fidelity with fewer tokens than full individual inference. Even when collective behavior emerges from individual interactions, the scale of interaction need not determine the scale of prediction.
\par

\fontsize{9}{9.5}\selectfont
\setlength{\bibsep}{2.5pt plus 0.5pt minus 0.5pt}

\normalsize
\clearpage
\appendix
\twocolumn[{\begin{@twocolumnfalse}
\vspace*{-0.8em}
\begin{center}
{\fontsize{20}{23}\selectfont\bfseries\color{SFNavy}Appendix\par}
\end{center}
\section{Reasoning Across Scales}
\label{app:training}
\end{@twocolumnfalse}
\begin{minipage}{\textwidth}
\captionsetup{type=table}
\centering
\setlength{\tabcolsep}{4pt}
\renewcommand{\arraystretch}{1.1}
\newcommand{\question}[1]{\raggedright\arraybackslash\hyphenpenalty=10000 #1}
\begin{tabular*}{\textwidth}{@{\extracolsep{\fill}}p{.175\textwidth}p{.25\textwidth}p{.245\textwidth}p{.251\textwidth}@{}}
\toprule
Dimension & \micro{} & \group{} & \macro{} \\
\midrule
\question{Resonance} & \question{How does the message relate to this reader's interests?} & \question{Do members share an interest or differ in their responses?} & \question{How widely does the message appeal across audiences?}\\[4pt]
\question{Norms and public persona} & \question{Would sharing fit the reader's relationships and public identity?} & \question{What does sharing signal in this community?} & \question{Do credible or multiple sources reinforce the message?}\\[4pt]
\question{Thresholds and tendencies} & \question{What favors a public share over a like, a reply or no action?} & \question{Will only an active minority participate?} & \question{Will diffusion stop, stay local or branch out?}\\
\bottomrule
\end{tabular*}
\caption{Social reasoning across scales. Each row illustrates one dimension of CSSR for information diffusion. Observed actions supply the targets.}
\label{tab:prompts}
\end{minipage}

\par\bigskip
\begin{minipage}{\textwidth}
\captionsetup{type=figure}
\centering
\includegraphics[width=\linewidth]{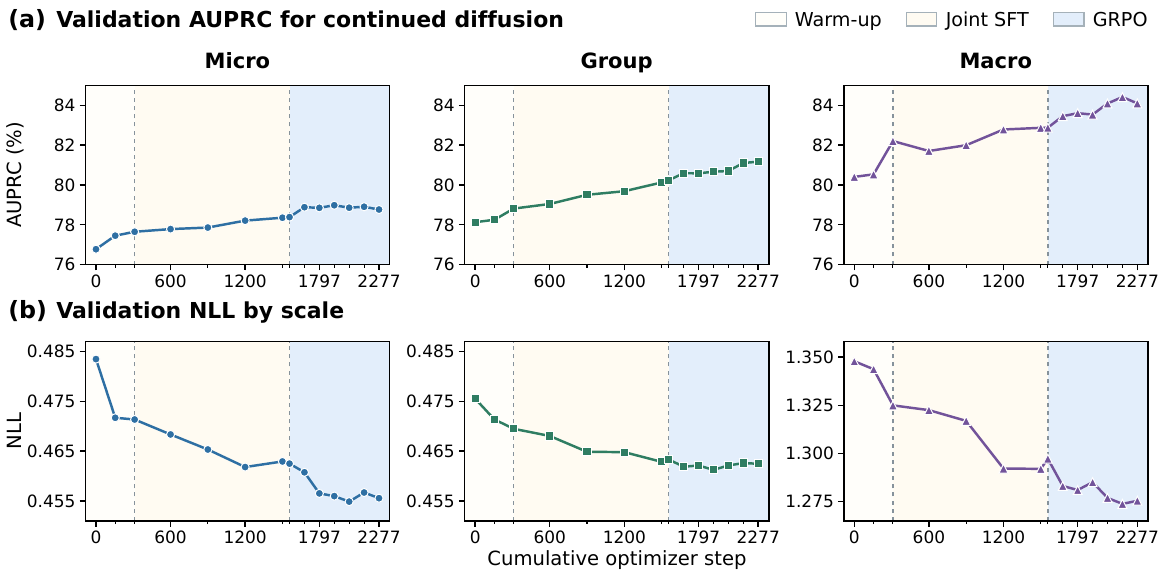}
\caption{Validation performance of SocietyFold-4B across training. (a) AUPRC for continued diffusion on the same 3,084 nonempty validation prefixes at all three scales. Higher is better. (b) NLL per candidate for \micro{} and \group{} and per nonempty prefix for \macro{}. Lower is better. Each readout uses the final hidden state of the generated analysis.}
\label{fig:training}
\end{minipage}
\vspace{.8\baselineskip}
}]

\paragraph{Training dynamics}
At each checkpoint, we refit each readout on training labels for its scale. Figure~\ref{fig:training}a gives the absolute scores underlying the gains in Figure~\ref{fig:sf-training-dynamics}d. Before fine-tuning, continuation AUPRC is 76.77\% for \micro{}, 78.13\% for \group{} and 80.40\% for \macro{}.

\paragraph{Transfer}
After 311 steps of \micro{} training alone, cross-entropy on 4,973 held-out teacher analyses falls by 28.7\% for \group{} and 24.4\% for \macro{}. Validation NLL for observed outcomes falls by 1.28\% and 1.70\%, respectively (Figure~\ref{fig:training}b). At equal token budgets (Table~\ref{tab:sf-training-transfer}), specialists repeat examples within one scale while joint training covers more distinct examples.

\newpage
\paragraph{Analysis substitution}
We swap generated analyses between matched validation examples. We replace either the full analysis or one dimension while keeping the other two fixed. For each substitution, we recompute the final hidden state while holding the prompt, structured features, model weights and readout fixed.

We match examples without using outcome labels. Within each post and generation, we match individuals and groups by activity, follower count and analysis length. We also match groups by size. At \macro{}, we pair prefixes from posts that share a language and topic, favoring similar audiences, analysis lengths, generations and dates. We use the same matches for all substitutions (Table~\ref{tab:analysis}).

\twocolumn[{\begin{minipage}{\textwidth}
\captionsetup{type=table}
\centering\small
\setlength{\tabcolsep}{1.5pt}
\renewcommand{\arraystretch}{1.05}
\begin{tabular*}{\linewidth}{@{\extracolsep{\fill}}lrlrrr@{\hspace{13pt}}rrr@{}}
\toprule
\groupedhead{Scale} & \groupedhead{$n$} & \groupedhead{Part replaced}
& \multicolumn{3}{c}{\textbf{Negative log-likelihood}}
& \multicolumn{3}{c@{}}{\textbf{AUPRC}}\\
\cmidrule(lr){4-6}\cmidrule(l){7-9}
& & & Original & Rise ($\times 10^{-3}$) & 95\% CI & Original (\%) & Drop (pp) & 95\% CI \\
\midrule
\multirow{4}{*}{\micro{}} & \multirow{4}{*}{32,768} & Full analysis & \multirow{4}{*}{0.451} & 27.421 & [21.407, 34.083] & \multirow{4}{*}{10.612} & 5.769 & [4.381, 7.489] \\
 &  & Resonance &  & 4.182 & [2.050, 6.497] &  & 1.029 & [0.208, 1.910] \\
 &  & Norms &  & 8.472 & [5.163, 12.206] &  & 1.650 & [0.643, 2.712] \\
 &  & Thresholds &  & 8.073 & [5.402, 10.894] &  & 2.876 & [1.757, 4.189] \\
\midrule
\multirow{4}{*}{\group{}} & \multirow{4}{*}{31,520} & Full analysis & \multirow{4}{*}{0.459} & 7.016 & [5.250, 8.753] & \multirow{4}{*}{35.887} & 4.344 & [3.486, 5.188] \\
 &  & Resonance &  & 2.500 & [1.363, 3.636] &  & 1.263 & [0.816, 1.693] \\
 &  & Norms &  & 1.615 & [0.863, 2.374] &  & 1.030 & [0.535, 1.518] \\
 &  & Thresholds &  & 3.480 & [2.324, 4.636] &  & 1.853 & [1.317, 2.421] \\
\midrule
\multirow{4}{*}{\macro{}} & \multirow{4}{*}{2,993} & Full analysis & \multirow{4}{*}{1.280} & 97.006 & [73.280, 124.489] & \multirow{4}{*}{84.152} & 3.090 & [1.873, 4.314] \\
 &  & Resonance &  & 64.481 & [46.188, 86.711] &  & 2.081 & [1.102, 3.048] \\
 &  & Norms &  & 8.346 & [1.478, 15.797] &  & 0.251 & [\textminus{}0.341, 0.867] \\
 &  & Thresholds &  & 6.023 & [\textminus{}3.189, 14.999] &  & \textminus{}0.044 & [\textminus{}0.647, 0.512] \\
\bottomrule
\end{tabular*}
\caption{Analysis substitution on the validation set. Original scores use SocietyFold-4B's own analyses on the $n$ matched examples at each scale. We report paired 95\% intervals for each change in the same units, using 2,000 bootstrap resamples of posts with matches held fixed.}
\label{tab:analysis}
\end{minipage}
\vspace{.6\baselineskip}
}]

\paragraph{Reasoning dimensions}
Figure~\ref{fig:training}a evaluates continuation at all three scales. Table~\ref{tab:analysis} uses each scale's own prediction target from Table~\ref{tab:sf-training-stages}. AUPRC measures individual sharing at \micro{}, any sharing within a group at \group{}, and continued diffusion at \macro{}.

Replacing the full analysis reduces AUPRC by 5.77, 4.34 and 3.09 percentage points at \micro{}, \group{} and \macro{}, respectively. Among individual dimensions, replacing thresholds produces the largest estimated drop at \micro{}, while replacing resonance produces the largest drop at \macro{} (Figure~\ref{fig:analysis}). These changes measure sensitivity to the generated text on each task.

\begin{figure}[!ht]
  \centering
  \resizebox{\linewidth}{!}{\begin{tikzpicture}[x=1pt,y=1pt,inner sep=0pt,outer sep=0pt,
    every node/.style={font=\fontfamily{phv}\fontsize{8}{9}\selectfont,text=black!93},
    tick/.style={font=\fontfamily{phv}\fontsize{7.8}{8.6}\selectfont,anchor=north},
    axis/.style={black!85,line width=.48pt},
    zero/.style={black!54,line width=.48pt,dash pattern=on 1.9pt off 1.6pt}]
\definecolor{crpsblue}{HTML}{126EAE}
\definecolor{aporange}{HTML}{D66B12}
\tikzset{crps/.style={shift={(60,0)},x=3.55pt},ap/.style={shift={(152,0)},x=26pt}}
\node[anchor=base] at (85.4,12) {\textbf{(a)}\enspace Log-CRPS rise ($\times 10^{-3}$)};
\node[anchor=base] at (191.65,12) {\textbf{(b)}\enspace AUPRC drop (pp)};
\def\rowpitch{12.5}
\pgfmathsetmacro{\axisY}{-3*\rowpitch-8.5}
\newcommand{\effectaxis}[4]{\begin{scope}[#1]
    \draw[zero] (0,6)--(0,\axisY);
    \begin{scope}[shift={(0,\axisY)}]
      \draw[axis] (#2,0)--(#3,0);
      \foreach \x in {#4}{
        \draw[axis] (\x,0)--(\x,-2.3);
        \node[tick] at (\x,-4.6) {\ifnum\x<0 \textminus{}5\else\x\fi};
      }
    \end{scope}
  \end{scope}}
\effectaxis{crps}{-5.7}{20}{-5,0,5,10,15,20}
\effectaxis{ap}{-0.2}{3.25}{0,1,2,3}
\newcommand{\effectbar}[4]{\draw[#1,line width=.92pt] (#3,0)--(#4,0);
  \fill[#1] (#2,0) ++(-1.92pt,-1.92pt) rectangle ++(3.84pt,3.84pt);}
\newcommand{\texteffect}[8]{\begin{scope}[shift={(0,{-\rowpitch*#1})}]
    \node[anchor=west] at (0,0) {#2};
    \begin{scope}[crps]\effectbar{crpsblue}{#3}{#4}{#5}\end{scope}
    \begin{scope}[ap]\effectbar{aporange}{#6}{#7}{#8}\end{scope}
  \end{scope}}
\texteffect{0}{Micro}{4.7782207}{-1.1744808}{10.7066419}{2.1028622}{1.3614472}{2.9168022}
\texteffect{1}{Group}{8.6748231}{3.7506274}{13.5668311}{1.6800061}{0.9983992}{2.4356094}
\texteffect{2}{Macro}{6.5306277}{1.5931658}{11.5486883}{2.1816413}{1.4163058}{3.0411532}
\texteffect{3}{Adaptive}{13.6254232}{9.0344094}{18.2802131}{2.1850136}{1.4620043}{2.9980044}
\end{tikzpicture}}
  \caption{Text substitution on the test set. Positive values favor the original text. Bars show paired 95\% bootstrap intervals over 1,467 matched posts.}
\label{fig:sf-text}
\end{figure}
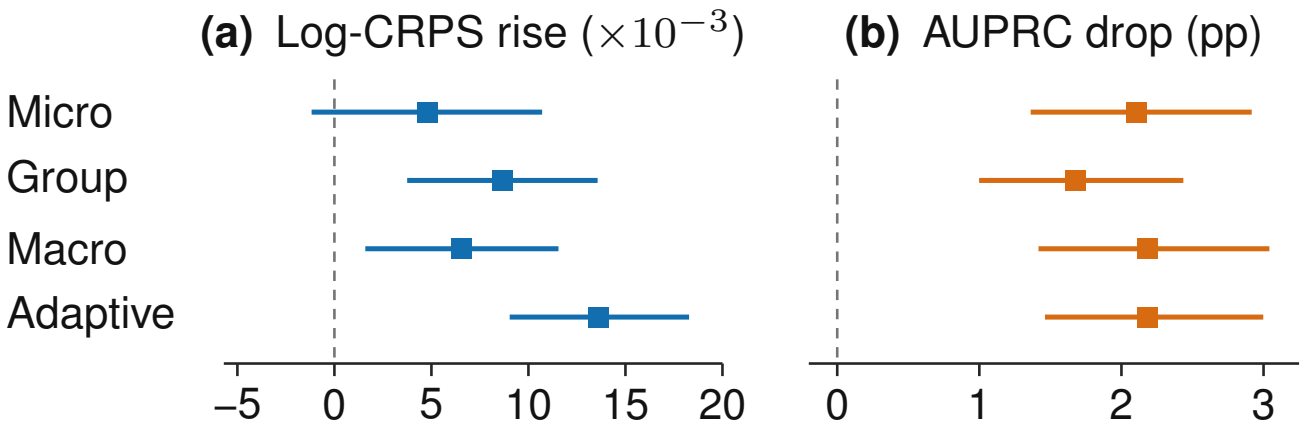

\paragraph{Post content}
We exchange texts between test posts matched by language, topic and publication time, holding authors, audiences and histories fixed. Continuation AUPRC falls across all four settings (Figure~\ref{fig:sf-text}). For \adaptive{}, Log-CRPS rises from 0.1630 to 0.1766 (8.4\%).

\paragraph{Group forecasts}
Replacing each learned group distribution with a binomial of equal size and mean raises test Log-CRPS from 0.1759 to 0.1784. Distribution shape thus helps predict participation even at a fixed mean.

\newpage
\section{Predictive Closure}
\label{app:closure}

\paragraph{Continuation}
Let $\ell_G$ and $\ell_P$ be the continuation log odds from the group convolution and population head. We discount shared sources before convolution. For audience size $N$, let $z$ be standardized $\log(1+N)$ clipped below at zero. With $a=1/(1+\lambda z^2)$, the fused log odds are
\begin{equation}
\label{eq:continuation}
b_0+b_G\ell_G+b_P[a\ell_P+(1-a)\ell_G].
\end{equation}

\paragraph{Positive counts}
We average corresponding conditional quantiles, capped at the quantiles of the undiscounted group sum. For $M$ groups, the population weight is
\begin{equation}
\label{eq:weight}
w=\frac{v_G[1+\rho(M-1)]}
{v_G[1+\rho(M-1)]+(d+\alpha d^2)/a}.
\end{equation}
Here $v_G$ is the conditional variance of the group sum, $\alpha$ the population head's negative binomial dispersion, and $d$ the mean of the two forecasts of excess above one. We fit the fusion parameters on training posts.

\paragraph{Conditional sampling}
We weight feasible allocations by the product of adjusted group probabilities. A lightweight model scores members from past behavior and group context. Subsets of size \(o_m^{\mathrm{group}}\) are weighted by the product of their members' final odds.

\begin{table}[!ht]
\centering\small
\captionsetup{skip=6pt}
\setlength{\tabcolsep}{2pt}
\renewcommand{\arraystretch}{1.13}
\begin{tabular*}{\linewidth}{@{\extracolsep{\fill}}lrr@{}}
\toprule
Variant & Log-CRPS\down & \begin{tabular}[c]{@{}c@{}}Continuation\\Brier\down\end{tabular} \\
\midrule
\textbf{Predictive Closure} & \textbf{0.1623} & \textbf{0.1409} \\
\midrule
\enspace w/o count fusion & 0.1654 & \textbf{0.1409} \\
\enspace w/o source discount & 0.1632 & 0.1419 \\
\enspace w/o fusion corrections & 0.1638 & 0.1411 \\
\bottomrule
\end{tabular*}
\caption{Predictive Closure on the test set. Without count fusion, groups alone predict positive counts. Without corrections, we use variance weights without the cap.}
\label{tab:ablation}
\end{table}

\setlength{\dblfloatsep}{22pt}
\twocolumn[{\section{Evaluation and Additional Results}
\label{app:metrics}
}]

\begin{table*}[!b]
\centering
\setlength{\tabcolsep}{0.85pt}
\renewcommand{\arraystretch}{1.30}
\begin{tabular*}{\textwidth}{@{\extracolsep{\fill}}l*{7}{r}@{\hspace{10pt}}*{6}{r}@{}}
\toprule
\multirow[c]{2}{*}[-7pt]{Scale}
& \multicolumn{7}{c}{\textbf{Next-generation prediction (NGP)}}
& \multicolumn{6}{c}{\textbf{Free-running simulation (FRS)}}\\
\cmidrule(lr){2-8}\cmidrule(l){9-14}
& \scaleheading{MAE\down} & \scaleheading{Growth\\MAE\down} & \scaleheading{Stop\\MAE\down}
& \scaleheading{Log-\\CRPS\down} & \scaleheading{AUPRC\\(\%)\up}
& \scaleheading{Tokens\\(M)} & \scaleheading{Ratio\\(\%)}
& \scaleheading{Log-\\Gen-L1\down} & \scaleheading{Size\\MAE\down}
& \scaleheading{Wiener\\error\down} & \scaleheading{Tree\\edit\down}
& \scaleheading{Tokens\\(M)} & \scaleheading{Ratio\\(\%)}\\
\midrule
Micro & 1.106 & 2.673 & 0.550 & 0.242 & 78.765 & 219.633 & 100.000 & 1.637 & 5.665 & 0.771 & 6.088 & 263.635 & 100.000 \\
Group & 0.963 & 2.107 & 0.569 & 0.213 & 81.170 & 37.267 & 16.968 & 1.405 & 3.533 & 0.719 & 3.892 & 27.584 & 10.463 \\
Macro & 0.932 & 1.908 & 0.617 & 0.194 & 84.098 & 3.883 & 1.768 & 1.411 & 3.366 & 0.724 & 3.805 & 3.333 & 1.264 \\
\midrule
Adaptive & \textbf{0.752} & \textbf{1.802} & \textbf{0.406} & \textbf{0.170} & \textbf{84.199} & 51.756 & 23.565 & \textbf{1.237} & \textbf{3.085} & \textbf{0.649} & \textbf{3.303} & 35.890 & 13.614 \\
\bottomrule
\end{tabular*}
\caption{Simulation performance on the validation set. All methods use SocietyFold-4B. Token ratios use independent \micro{} simulation on each task as the reference.}
\label{tab:scales-val}
\end{table*}

\begin{table*}[!b]
\centering
\renewcommand{\arraystretch}{1.30}
\setlength{\tabcolsep}{1.6pt}
\newcommand{\sfcol}[1]{\begin{tabular}[c]{@{}c@{}}#1\end{tabular}}
\begin{tabular*}{\linewidth}{@{\extracolsep{\fill}}clcc@{\hspace{9pt}}ccccc@{}}
\toprule
\smash{\raisebox{-17pt}{\sfcol{Count\\prediction}}} &
\smash{\raisebox{-17pt}{\begin{tabular}[c]{@{}l@{}}Participant\\selection\end{tabular}}} &
\multicolumn{2}{c}{\textbf{NGP}} &
\multicolumn{5}{c@{}}{\textbf{FRS}}\\
\cmidrule(lr){3-4}\cmidrule(l){5-9}
& & AUROC\up & NDCG\up & \sfcol{Log-\\Gen-L1\down} & \sfcol{Size\\MAE\down} & \sfcol{Wiener\\error\down} & \sfcol{Tree\\edit\down} & \sfcol{Token\\ratio (\%)} \\
\midrule
\micro{} & Independent & 0.745 & 0.603 & 1.877 & 11.529 & 0.730 & 12.991 & 100.000 \\
\midrule
 & Random & 0.500 & 0.465 & 1.297 & 4.683 & 0.646 & 4.981 & 3.208 \\
 & Full \micro{} & 0.745 & 0.603 & \textbf{1.262} & \textbf{4.245} & \textbf{0.640} & 4.892 & 33.289 \\
\multirow{-3}{*}{Predictive Closure} & Selective \micro{} (Ours) & \textbf{0.791} & \textbf{0.636} & 1.276 & 4.473 & \textbf{0.640} & \textbf{4.866} & 6.629 \\
\bottomrule
\end{tabular*}
\caption{Participant selection on the test set. Under \closure{}, Full \micro{} queries every member of each group with partial participation. Random samples uniformly. Token ratios are relative to independent \micro{} simulation.}
\label{tab:participant-selection}
\end{table*}

\setlength{\parskip}{0.62em}
\paragraph{Audience availability}
Of the test candidates, 99.61\% had activity outside the focal cascade after an eligible source appeared and within the 24-hour window. This includes 98.11\% of sharers and 99.65\% of non-sharers, counting each account once per cascade.

\paragraph{Prediction}
Tables~\ref{tab:sf-training-stages} and~\ref{tab:sf-training-transfer} report NLL per candidate for \micro{} and \group{} and per nonempty prefix for \macro{}. Group NLL omits the multinomial constant. AUPRC denotes average precision.

NGP count errors average over qualifying prefixes within each post, then equally over qualifying posts. Empty audiences have zero predicted and observed sharers. For nonempty audiences, we score continuation by AUPRC and the distribution of $\log(1+y)$ by CRPS, where $y$ counts eligible sharers. We average Log-CRPS within posts, then across posts, assigning zero to posts with no nonempty prefix.

\paragraph{Simulation}
Only simulated actions update cumulative counts. Tree edit distance counts edges outside the largest common rooted subtree, ignoring sibling order. At the 512-sharer cap, we score completed structure and minimize count error over possible completions.

\newpage
\paragraph{Comparisons}
Table~\ref{tab:sf-models} uses one action per candidate, sampled from answer probabilities for Qwen3.5 and DeepSeek, sampled from the readout for SocietyFold-4B, or returned directly by the other models.

APS interpolates prototype predictions and queries outliers. Audits correct expected counts in NGP and guide future allocation in FRS. GASim queries by neighborhood entropy and predicts remaining actions with graph attention. Both use Poisson binomial count distributions in NGP.

\paragraph{Scale and selection}
The best fixed scale for NGP Log-CRPS shifts from \macro{} on validation to \group{} on test (Tables~\ref{tab:scales-val} and~\ref{tab:sf-sim}). For each metric we compare \adaptive{} to the best fixed scale on that split using 10,000 paired bootstrap samples of posts.

In Table~\ref{tab:participant-selection}, we average AUROC and NDCG over groups with partial participation in both observed and sampled counts, then over seeds. Separately, we sum correctly identified sharers across all test prefixes and compare the ten-seed means at fixed group counts. Token ratios compare total input and output tokens across all scales with the \micro{} total for the same task and split.
\end{document}